\documentclass[11pt]{article}
\usepackage{amsmath}

\usepackage{acl}

\usepackage{times}
\usepackage{latexsym}
\usepackage{multirow}
\usepackage[T1]{fontenc}

\usepackage[utf8]{inputenc}

\usepackage{microtype}

\usepackage{inconsolata}

\usepackage{graphicx}
\usepackage{algorithm}
\usepackage{algpseudocode}

\title{ReAscent: Recursive Self-Improvement Beyond Reinforcement Learning Plateaus}

\author{Guanyu Wang$^{*}$ \and Xu Chu$^{*\dagger}$ \\
  Peking University \\
  \texttt{wgy2023@stu.pku.edu.cn} \quad \texttt{chuxu@stu.pku.edu.cn} \\
  {\small $^{*}$Equal contribution \qquad $^{\dagger}$Corresponding author}}

\begin{document}
\maketitle

\begin{abstract}
Recursive self-improvement (RSI) methods based on iterative weight updates typically construct training signals from the previous generation's problem-solving experience and rely primarily on reinforcement learning (RL) to update the language model's weights.
During RL, however, gradient interference across problems causes the model to forget some solutions as it learns others.
Performance plateaus when forgetting offsets the gains from learning new solutions.
We introduce \textbf{ReAscent}, an RSI method that uses distillation to reduce forgetting during subsequent RL.
In each round, we initialize the student with the weights of the original model.
Through on-policy distillation (OPD), the student inherits its predecessor's strategies and closely matches its performance while returning to a learning state in which the acquisition rate exceeds the forgetting rate.
The student then explores new solutions independently using Group Relative Policy Optimization (GRPO) and becomes the teacher for the next round.
Experiments on mathematical reasoning, code generation, and question answering show that ReAscent surpasses the performance plateau of a single RL run and yields further gains over multiple rounds without additional training data or a larger model.
\end{abstract}

\section{Introduction}
\label{sec:introduction}

\begin{figure}[t]
  \centering
  \includegraphics[width=\columnwidth]{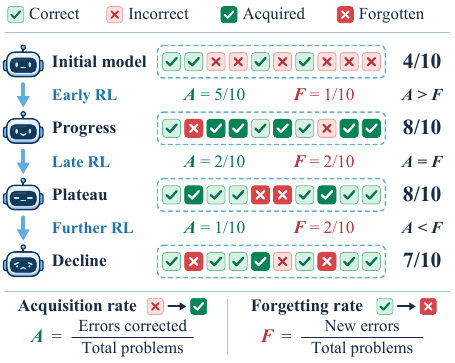}
  \caption{Acquisition and forgetting during RL. Each column tracks one of ten illustrative test questions. As training progresses, performance improves ($A>F$), plateaus ($A=F$), and eventually declines ($A<F$).}
  \label{fig:acquisition-forgetting}
\end{figure}

Recursive self-improvement (RSI) aims to enable intelligent systems to use the new capabilities they acquire to further improve themselves.
For large language models (LLMs), the targets of improvement include agent workflows \citep{yin-etal-2025-godel,surina2026waiting}, external memory and skills \citep{yu2026recuris,wang2026metaskill}, and model weights \citep{shen2025satori,li2026rise}.
Existing methods for iterative weight updates use the previous generation's experience to construct new supervision signals.
For example, they synthesize training samples that target the model's weaknesses \citep{liang2025sws}, fine-tune the base model on successful solutions \citep{shen2025satori}, or extrapolate a teacher policy along the direction of recent updates \citep{li2026rise}.
These methods \citep{rl-1,rl-2,rl-3} generally rely on reinforcement learning (RL) to improve model performance.
However, they focus on using the previous generation's experience to help the model acquire new strategies and solve more problems it previously answered incorrectly, while overlooking the loss of existing capabilities during training.

To formalize how acquisition and forgetting affect training gains, we compare the model's answers on the same evaluation set before and after a window of RL training.
We define the \emph{acquisition rate} as the proportion of all evaluation problems on which the model's answer changes from incorrect to correct, and the \emph{forgetting rate} as the proportion on which its answer changes from correct to incorrect.
The difference between these two rates gives the \textbf{learning state value}, whose sign and magnitude quantify the model's potential for improvement over a fixed training window.
Early in training, the acquisition rate typically exceeds the forgetting rate, the learning state value is positive, and model performance steadily improves.
As the forgetting rate approaches the acquisition rate, overall performance becomes difficult to improve even as the model continues to learn new strategies \citep{zeng2025rloop,qin2026turnover}.
As shown in Figure~\ref{fig:acquisition-forgetting}, during the training process, forgetting gradually offsets the gains from acquisition, limiting the maximum performance the model can achieve through RSI.

Increasing gradient interference across training examples during RL helps explain this phenomenon, as reinforcing one solution can impair the model's ability to solve other problems \citep{nguyen2026reasoningboundary}.
When the resulting losses roughly offset the gains from correcting errors, the model's learning state value approaches zero.
For the model to keep improving across iterations, it must overcome the learning bottleneck caused by forgetting so that the gains from each round of training can accumulate across generations.
We therefore argue that the key to overcoming this performance bottleneck in RSI is to \textit{preserve the model's existing problem-solving ability while reducing the forgetting rate during subsequent RL, which in turn restores a positive learning state value}.

To this end, we propose \textbf{ReAscent}, an RSI method that alternates on-policy distillation (OPD) with RL.
Prior work has shown that an OPD student initialized from the same pretrained model as its RL teacher can nearly match the teacher's performance with smaller parameter changes concentrated in fewer directions \citep{wang2026postrl}.
Inheriting strategies in this way thus helps reduce gradient interference across problems during subsequent RL, allowing the student's acquisition rate to exceed its forgetting rate again and restoring its potential for further improvement.
In each round, we freeze the previous generation's model as the teacher and initialize a student of the same size from the same pretrained base model.
The student inherits the previous generation's problem-solving strategies through OPD \citep{agarwal2024gkd}.
It then trains independently, using verifier feedback to further improve its performance through Group Relative Policy Optimization (GRPO) \citep{shao2024deepseekmath}.
The trained student then becomes the teacher for the next round.

Our experiments across multiple tasks show that, with model size and verification rules held fixed and no additional training data, students can repeatedly surpass teachers whose performance has plateaued and in turn guide the next generation to even higher performance.
ReAscent thus enables multiple rounds of self-improvement without requiring additional training data.

Our three main contributions are as follows.
\begin{itemize}
    \item We identify the deterioration of the model's learning state as a key factor limiting performance gains across successive generations in weight-based RSI.
    \item We propose \textbf{ReAscent}, a weight-based RSI method that alternates between OPD and RL. In each round, OPD restores a positive learning state, enabling further improvement through RL.
    \item ReAscent outperforms other weight-based RSI methods across six datasets and achieves sustained gains over multiple rounds without additional training data.
\end{itemize}

\section{Related Work}
\label{sec:related-work}

\subsection{Recursive Self-Improvement through Iterative Weight Updates}

In weight-based RSI, each generation of a language model provides training signals for optimizing the weights of its successor.
Existing methods differ in how they derive these signals from the model's problem-solving experience.
SwS~\citep{liang2025sws} identifies concepts in problems the model repeatedly fails to solve and generates new problems targeting those concepts for subsequent RL.

Satori~\citep{shen2025satori} and RLoop~\citep{zeng2025rloop} both use supervised fine-tuning (SFT) to transfer strategies across rounds but differ in how they select demonstrations and initialize the student.
Satori selects solutions to difficult problems from the outputs of the first-round RL model and uses them to fine-tune the original base model.
RLoop collects correct solutions throughout each RL round, selects those for problems with low success rates, and fine-tunes the checkpoint from the start of that round.

RISE~\citep{li2026rise} constructs a temporary teacher by extrapolating in the direction of recent RL updates.
The current model then learns to match the teacher's next-token distributions through on-policy distillation (OPD).

In ReAscent, the previous generation serves as a fixed teacher and provides feedback on the new student's own reasoning trajectories.
This requires neither preselected demonstrations nor the assumption that recent update directions remain beneficial after performance plateaus.
With model size and verification rules fixed, ReAscent surpasses the plateau of a single RL run and improves over multiple rounds without additional training data.

\subsection{On-Policy Distillation and Reinforcement Learning}

OPD~\citep{agarwal2024gkd} trains the student to match the teacher's next-token distribution on prefixes generated by the student.
In DCE~\citep{yin2026recursive}, the same model serves as both student and teacher, but only the teacher receives the reference solution.
The teacher adopts the student's weights after each update.

Both the distillation method and the choice of teacher can affect subsequent RL gains.
At comparable post-distillation accuracy, OPD students can gain more from RL than SFT students \citep{dong2026rlstarts,acikgoz2026synergy}.
Experiments with NPD~\citep{qin2026near} compare students distilled from two checkpoints of the same training run.
The student taught by the earlier checkpoint trails its counterpart at the end of distillation but overtakes it during RL.

Building on these findings, we evaluate strategy transfer by the gains students achieve during subsequent RL.
Over multiple rounds, we examine whether students can surpass teachers whose performance has plateaued and pass on their gains to the next generation.

\subsection{Acquisition and Forgetting during Reinforcement Learning}

At an RL plateau, the model continues to correct earlier errors, but forgetting offsets these gains \citep{zeng2025rloop,qin2026turnover}.
Gradient interference across training examples can make correct solutions to some problems less likely as the model learns to solve others \citep{nguyen2026reasoningboundary}.

ReMind~\citep{qin2026turnover} periodically revisits previously mastered problems and queues any the model answers incorrectly for further review.
Near a plateau, AGN~\citep{xia2026beyond} reduces noise in gradient estimates by drawing additional samples for problems that initially elicit both correct and incorrect responses.

While ReMind and AGN adjust sampling during RL, ReAscent changes the starting policy for the next round.
Following prior work, we compare the model's answers to each evaluation problem before and after RL.
With sampling rules and the number of RL steps held fixed, OPD students show higher acquisition rates and lower forgetting rates than teachers that continue training from a plateau.

\section{Method}
\label{sec:method}

\begin{figure*}[t]
  \centering
  \includegraphics[width=\textwidth]{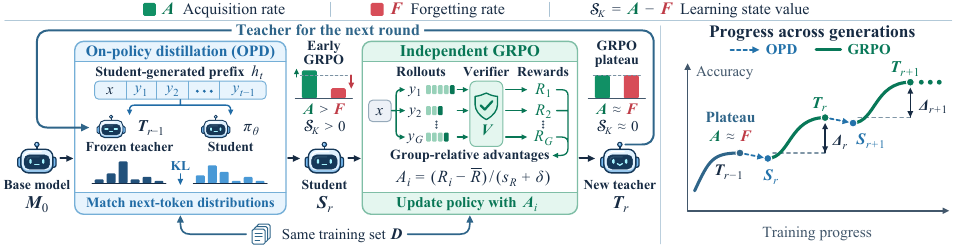}
  \caption{\textbf{The ReAscent framework for recursive self-improvement.}
  In the left panel, a student initialized from $M_0$ inherits the strategies of $T_{r-1}$ through OPD and then trains independently with GRPO to become the next teacher $T_r$.
  In particular, $T_0$ is the initial teacher trained to convergence with GRPO.
  The bars illustrate how OPD enables the student to closely match the teacher's plateau performance ($A\approx F$) while restoring a positive learning state ($A>F$) for subsequent GRPO.
  The right panel shows the performance gains $\Delta_r$ and $\Delta_{r+1}$ over two consecutive rounds, with the ellipsis indicating further iterations.}
  \label{fig:reascent}
\end{figure*}

ReAscent enables recursive self-improvement in language models by alternating on-policy distillation (OPD) and reinforcement learning (RL).
As shown in Figure~\ref{fig:reascent}, we first apply RL to the pretrained base model $M_0$ to obtain the initial teacher $T_0$.
In round $r$, we freeze the previous teacher $T_{r-1}$ and initialize a student of the same size from $M_0$.
Through OPD, the student inherits the teacher's problem-solving strategies, closely matches its performance, and returns to a learning state in which acquisition outpaces forgetting.
The student $S_r$ then trains independently using Group Relative Policy Optimization (GRPO).
The resulting model $T_r$ takes over as the teacher for the next generation.
The base model, training set $\mathcal D$, verification rules $V$, and model size remain fixed across rounds.

\subsection{Learning State and Progress Across Generations}
\label{sec:learning-state}

To study acquisition and forgetting during RL, we compare the model's answers to each problem in the same evaluation set before and after a training window \citep{zeng2025rloop,qin2026turnover}.
For an evaluation set $\mathcal E$, let $c_\theta(x)\in\{0,1\}$ indicate whether model $\theta$ answers problem $x$ correctly under fixed decoding and scoring rules, with $1$ for a correct answer and $0$ for an incorrect one.
Let $\theta_i$ and $\theta_j$ denote the models at the start and end of the window, respectively.
We write $c_i(x)=c_{\theta_i}(x)$ and $c_j(x)=c_{\theta_j}(x)$.
We define the acquisition rate $A(\theta_i,\theta_j)$ and the forgetting rate $F(\theta_i,\theta_j)$ as the proportions of all evaluation problems on which the answer changes from incorrect to correct and from correct to incorrect, respectively.
\begin{equation}
\label{eq:rates}
\begin{aligned}
A(\theta_i,\theta_j)
&=\frac{1}{|\mathcal E|}\sum_{x\in\mathcal E}\mathbf{1}[c_j(x)>c_i(x)],\\
F(\theta_i,\theta_j)
&=\frac{1}{|\mathcal E|}\sum_{x\in\mathcal E}\mathbf{1}[c_j(x)<c_i(x)].
\end{aligned}
\end{equation}
Where $\mathbf{1}[\cdot]$ is the indicator function, which equals $1$ if the condition holds and $0$ otherwise.

To quantify a model's potential for improvement, we define the \emph{learning state value} as the difference between the acquisition and forgetting rates over $K$ RL steps starting from $\theta$,
\begin{equation}
\label{eq:learning-state}
\mathcal S_K(\theta)
=A(\theta,U_K(\theta))-F(\theta,U_K(\theta)),
\end{equation}
where $U_K(\theta)$ denotes the model obtained after $K$ steps of RL training.
Table~\ref{tab:learning-state} summarizes the relationship between the learning state value and changes in model performance.

\begin{table}[t]
  \centering
  \small
  \renewcommand{\arraystretch}{1.18}
  \setlength{\tabcolsep}{3pt}
  \begin{tabular*}{\columnwidth}{@{\extracolsep{\fill}}ccc@{}}
    \hline
    Learning state value & $A$ vs.\ $F$ & Performance \\
    \hline
    $\mathcal S_K(\theta)>0$        & $A>F$       & Improves \\
    $\mathcal S_K(\theta)\approx 0$ & $A\approx F$ & Stagnates \\
    $\mathcal S_K(\theta)<0$        & $A<F$       & Declines \\
    \hline
  \end{tabular*}
  \caption{Learning state values and changes in performance over $K$ RL steps.}
  \label{tab:learning-state}
\end{table}

Even models with similar current performance can exhibit very different learning states over the same number of RL steps.
As shown in Figure~\ref{fig:acquisition-forgetting}, a model at a plateau still corrects errors, but forgetting over the same period almost entirely offsets these gains.
However, a model that corrects just as many errors while retaining more of its existing solutions can continue to improve.

Thus, even when the teacher's performance has plateaued, a student with comparable problem-solving ability and a higher learning state value can surpass the teacher through further RL.
We denote the model's accuracy by $p(\theta)=\frac{1}{|\mathcal E|}\sum_{x\in\mathcal E}c_\theta(x)$.
Let $S_r$ denote the student after distillation in round $r$ and $T_r=U_{K_r}(S_r)$ the next teacher obtained after $K_r$ steps of independent RL.
Writing $A_r=A(S_r,T_r)$ and $F_r=F(S_r,T_r)$, we have $A_r-F_r=\mathcal S_{K_r}(S_r)$.
We decompose the performance gain $\Delta_r$ from one round of recursive self-improvement as
\begin{equation}
\label{eq:round-gain}
\begin{aligned}
\Delta_r
&=\underbrace{p(T_r)-p(T_{r-1})}_{\text{Gain across generations}}\\[3pt]
&=\underbrace{p(S_r)-p(T_{r-1})}_{\text{Change due to OPD}}
  +\underbrace{A_r-F_r}_{\text{Learning state value}}.
\end{aligned}
\end{equation}

The goal of ReAscent is for each student to surpass its teacher ($\Delta_r>0$), so that gains accumulate across generations.
The total gain after $R$ rounds is
\begin{equation}
\Delta_{\mathrm{total}}
=\sum_{r=1}^{R}\Delta_r
=p(T_R)-p(T_0).
\end{equation}

Equation~\eqref{eq:round-gain} gives us two design objectives.
The first is to \textbf{preserve performance} by transferring as much of the previous generation's problem-solving ability as possible to the student.
The second is to \textbf{restore the learning state} by maintaining the student's ability to acquire new strategies while reducing forgetting during subsequent RL.
This allows acquisition to outpace forgetting again and raises the performance ceiling across iterations.

\subsection{Restoring the Learning State through On-Policy Distillation}
\label{sec:opd}

Prior work shows that distilling a learned policy into a newly initialized network helps mitigate the effects of early nonstationary training on generalization \citep{igl2021transient}.
Thus, OPD enables students to closely match the performance of their RL teachers with smaller and more directionally concentrated parameter updates\citep{wang2026postrl}.
This helps reduce gradient interference during subsequent RL, allowing the student to lower its forgetting rate while retaining its ability to acquire new strategies.
ReAscent therefore uses OPD to reset the starting point for RL in each round.

Specifically, in round $r$, we freeze the teacher $T_{r-1}$ and initialize the student policy $\pi_\theta$ from $M_0$.
For each training problem $x\in\mathcal D$, the student generates its own solution $y$.
At each student-generated reasoning prefix $h_t=(x,y_{<t})$, the teacher provides its next-token distribution as soft supervision \citep{agarwal2024gkd}.
We minimize the divergence between the two policies' predictive distributions on these prefixes using the distillation objective
\begin{equation}
\label{eq:opd}
\begin{aligned}
\mathcal L_{\mathrm{OPD}}(\theta)
&=\mathop{\mathrm E}\limits_{\substack{x\sim\mathcal D\\y\sim\pi_\theta(\cdot\mid x)}}\!
\left[\sum_{t=1}^{|y|}w_t D_t(\theta)\right],\\
D_t(\theta)&=D\!\left(\pi_{T_{r-1}}(\cdot\mid h_t),\pi_\theta(\cdot\mid h_t)\right).
\end{aligned}
\end{equation}
Here, $D$ measures the divergence between the teacher's and student's next-token distributions, and $w_t$ is the normalized weight of a valid response token.
The distilled student $S_r$ serves as the starting point for independent RL in this round.

\subsection{Recursive Self-Improvement through Independent Reinforcement Learning}
\label{sec:independent-rl}

After OPD, $S_r$ independently samples $G$ solutions $\{y_i\}_{i=1}^G$ for each problem $x$.
The verifier $V$ assigns each solution a reward $R_i=V(x,y_i)$ by summing its format and correctness scores.
We compute the advantage $A_i=(R_i-\bar R)/(s_R+\delta)$ using the group mean $\bar R$, standard deviation $s_R$, and a small constant $\delta>0$.
GRPO \citep{shao2024deepseekmath} maximizes
\begin{equation}
\label{eq:grpo}
\begin{aligned}
&\mathcal J_{\mathrm{GRPO}}(\theta)
=\frac{1}{G}\sum_{i=1}^{G}\mathrm E_t\Big[\min\!\big(\rho_i(t) A_i,\\
&\quad\operatorname{clip}(\rho_i(t),1{-}\epsilon,1{+}\epsilon)A_i\big)
-\beta D_{\mathrm{KL}}\Big],
\end{aligned}
\end{equation}
where $\rho_i(t)$ is the importance sampling weight, and $\epsilon$ and $\beta$ control the clipping range and the strength of the KL divergence penalty, respectively.

After the $K_r$ steps of GRPO required for convergence, the trained student $T_r$ replaces $T_{r-1}$ as the new teacher.
In the next round, a new student again starts from $M_0$ and inherits the problem-solving strategies of $T_r$.
The resulting update across generations is
\begin{equation}
\label{eq:recursion}
\mbox{\small $\displaystyle
T_r=\operatorname{GRPO}_{K_r}\!\left(
\operatorname{OPD}(M_0,T_{r-1},\mathcal D),\mathcal D,V
\right).$}
\end{equation}

As shown in Figure~\ref{fig:reascent}, once OPD brings the student's performance close to the teacher's and restores its learning state, the student can improve further through GRPO and surpass the teacher's plateau performance.
The next student inherits this stronger policy and, once its learning state is restored, surpasses the new teacher in turn.
As gains accumulate across generations, ReAscent improves performance over multiple rounds on the same set of training data without increasing model size, introducing additional training data, or relying on a stronger external teacher.

\begin{table*}[t]
  \centering
  \small
  \setlength{\tabcolsep}{2.7pt}
  \renewcommand{\arraystretch}{1.13}
  \begin{tabular*}{\textwidth}{@{\extracolsep{\fill}}lccccccc@{}}
    \hline
    Method & MathQA & GSM8K & TACO & MedXpertQA & CommonsenseQA & FinRAG & Macro-average \\
    \hline
    GRPO & 88.98 & 96.06 & 75.89 & 39.39 & 87.06 & 93.35 & 80.12 \\
    Satori & 91.26 & 96.44 & 77.98 & 42.22 & 87.71 & 95.65 & 81.88 \\
    RLoop & 91.46 & 96.13 & 78.68 & 42.98 & 87.88 & 95.95 & 82.18 \\
    RISE  & 90.72 & 96.29 & 77.55 & 41.46 & 88.12 & 94.90 & 81.51 \\
    \textbf{ReAscent} & \textbf{92.93} & \textbf{97.35} & \textbf{80.16} & \textbf{44.18} & \textbf{88.86} & \textbf{96.45} & \textbf{83.32} \\
    \hline
    Gain over GRPO & $+3.95$ & $+1.29$ & $+4.27$ & $+4.79$ & $+1.80$ & $+3.10$ & $+3.20$ \\
    \hline
  \end{tabular*}
  \caption{Accuracy (\%) on the six tasks. ReAscent consistently outperforms the initial GRPO teacher across all six tasks. For GRPO, we report the accuracy of the initial teacher. For ReAscent, we report the highest accuracy among the GRPO checkpoints saved across the rounds shown in Figure~\ref{fig:round-accuracy}. Accuracy gains over the initial GRPO teacher are reported in percentage points.}
  \label{tab:main-results}
\end{table*}

\begin{figure*}[ht]
  \centering
  \includegraphics[width=\textwidth]{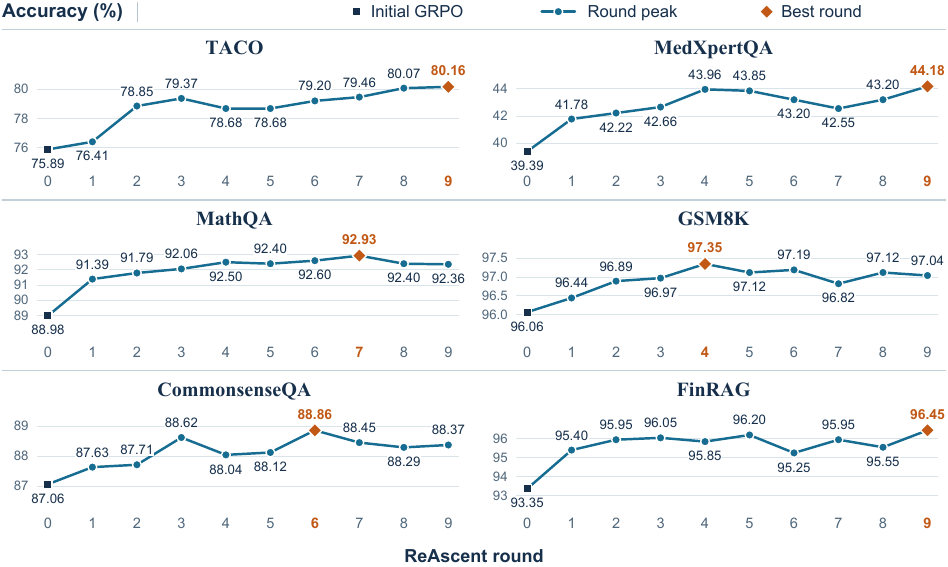}
  \caption{Accuracy of ReAscent across rounds of recursive self-improvement. Squares indicate the initial teacher, circles show the highest accuracy attained during GRPO in each round, and diamonds mark the best round for each task. Overall, accuracy shows an upward trend across tasks, despite occasional fluctuations between rounds.}
  \label{fig:round-accuracy}
\end{figure*}

\section{Experiments}
\label{sec:experiments}

\subsection{Experimental Setup}
\label{sec:experimental-setup}

\paragraph{Datasets.}
We evaluate ReAscent on six datasets spanning mathematical reasoning, code generation, and question answering.
For mathematical reasoning, MathQA \citep{ch4mathqa} presents mathematical word problems with five answer choices, whereas GSM8K \citep{ch4gsm8k} requires multiple steps of arithmetic reasoning.
For code generation, we use TACO~\citep{ch4taco}, which covers diverse algorithms and difficulty levels.
A generated Python solution is considered correct only if it passes all test cases.
For question answering, CommonsenseQA \citep{ch4commonsenseqa} tests commonsense reasoning in everyday situations , MedXpertQA \citep{ch4medxpertqa} tests expert-level medical reasoning , and FinRAG \citep{ch4finrag-1,ch4finrag-2} requires numerical reasoning over tables and accompanying text in financial reports.

\paragraph{Baselines.}
We use the initial teacher $T_0$, trained to convergence with GRPO, as our non-RSI baseline.
We also consider three representative weight-based RSI methods.
Satori \citep{shen2025satori} fine-tunes the original base model on correct solutions that the previous model generated for difficult problems.
Throughout each round of reinforcement learning, RLoop \citep{zeng2025rloop} collects correct solutions to problems with low success rates and uses them to fine-tune the model that began the round.
Both methods resume reinforcement learning after SFT.
RISE \citep{li2026rise} performs a GRPO update and constructs a temporary teacher by extrapolating in the direction of recent parameter updates for each batch of rollouts.
Before sampling the next batch, the updated model learns from this teacher through OPD on the same rollouts.
To ensure a fair comparison, we use GRPO for the RL stages of all methods.
And for each task, we keep the training dataset, GRPO hyperparameters, number of evaluations, and computational budget fixed across methods.

\paragraph{Implementation details.}
We adopt Qwen3.5-9B as the base model and perform full-parameter fine-tuning throughout all training stages.
Each training run is conducted on a single server equipped with eight NVIDIA H200 141GB GPUs.
For both OPD and GRPO, we use the Adam optimizer with a constant learning rate of $1\times 10^{-6}$ and a weight decay coefficient of $0.1$.
We use a global batch size of 32 prompts and a sampling temperature of 1.0 in both stages, with 4 reasoning trajectories sampled per prompt for OPD and 8 for GRPO.
In the main experiments, the OPD loss is a sampling-based estimate of the reverse KL divergence.
At evaluation time, we use greedy decoding to generate one response per problem, with a maximum length of 8,192 tokens.

\subsection{Main Results}
\label{sec:main-results}

\paragraph{ReAscent outperforms the initial teacher on all six tasks.}
As shown in Table~\ref{tab:main-results}, ReAscent consistently outperforms the initial GRPO teacher across all six tasks while keeping the model size, training dataset, and verification rules fixed.
The largest improvement occurs on MedXpertQA, where accuracy increases from 39.39\% to 44.18\%.
ReAscent also achieves gains of more than three percentage points on MathQA, TACO, and FinRAG, demonstrating its effectiveness across diverse reasoning tasks.

\begin{table*}[t]
  \centering
  \begin{minipage}[t]{0.482\textwidth}
  \vspace{0pt}
  \centering
  \footnotesize
  \setlength{\tabcolsep}{2pt}
  \renewcommand{\arraystretch}{1.32}
  \begin{tabular*}{\columnwidth}{@{\extracolsep{\fill}}lccr@{}}
    \hline
    Procedure & Before & After & Learning state value \\
    \hline
    \multicolumn{4}{@{}l}{\textit{MedXpertQA}} \\
    Continued GRPO & 39.39 & 39.17 & $-0.22$ \\
    ReAscent & 40.26 & \textbf{41.57} & \textbf{+1.31} \\
    \hline
    \multicolumn{4}{@{}l}{\textit{FinRAG}} \\
    Continued GRPO & 93.35 & 91.80 & $-1.55$ \\
    ReAscent & 93.10 & \textbf{95.40} & \textbf{+2.30} \\
    \hline
  \end{tabular*}
  \caption{Accuracy (\%) before and after GRPO in the first round. The learning state value is expressed in percentage points.}
  \label{tab:continuation}
\end{minipage}\hfill
  \begin{minipage}[t]{0.482\textwidth}
  \vspace{0pt}
  \centering
  \footnotesize
  \setlength{\tabcolsep}{2pt}
  \renewcommand{\arraystretch}{1.32}
  \begin{tabular*}{\columnwidth}{@{\extracolsep{\fill}}lcccc@{}}
    \hline
    Method & $T_0$ & R1 & R2 & R3 \\
    \hline
    \multicolumn{5}{@{}l}{\textit{MedXpertQA}} \\
    SFT & 39.39 & 41.24 & 41.02 & 41.78 \\
    OPD & 39.39 & 41.78 & 42.22 & \textbf{42.66} \\
    \hline
    \multicolumn{5}{@{}l}{\textit{FinRAG}} \\
    SFT & 93.35 & 94.65 & 95.65 & 94.70 \\
    OPD & 93.35 & 95.40 & 95.95 & \textbf{96.05} \\
    \hline
  \end{tabular*}
  \caption{Peak accuracy (\%) in each round for the two methods of transferring the teacher's strategy.}
  \label{tab:strategy-transfer}
\end{minipage}
\end{table*}

\paragraph{Gains accumulate over multiple rounds of recursive self-improvement.}
As shown in Figure~\ref{fig:round-accuracy}, accuracy exhibits an overall upward trend across successive rounds, despite occasional declines between rounds.
Although the number of iterations required to reach peak performance varies across datasets, ReAscent achieves performance gains over multiple rounds on all six tasks.
These results demonstrate the broad applicability of ReAscent as a method for recursive self-improvement across diverse tasks.

\section{Ablation Studies}
\label{sec:ablations}

\subsection{The OPD-Based Reset Enables Further Gains from GRPO}
\label{sec:continue-grpo}

One possible explanation for the performance gains of ReAscent is that the initial teacher has not yet converged and could achieve comparable performance through continued GRPO alone.
To examine this possibility, we compare two training procedures starting from the same teacher checkpoint.
We either continue GRPO directly from the teacher's weights and optimizer state or reset the optimization starting point through OPD as in ReAscent.
Both procedures perform the same number of additional GRPO epochs.

\begin{table*}[t]
  \centering
  \small
  \setlength{\tabcolsep}{3pt}
  \renewcommand{\arraystretch}{1.27}
  \begin{tabular*}{\textwidth}{@{\extracolsep{\fill}}lllrrr@{}}
    \hline
    Dataset & Initial weights & Update direction & Acquisition rate $\uparrow$ & Forgetting rate $\downarrow$ & Learning state value $\uparrow$ \\
    \hline
    \multirow{4}{*}{MedXpertQA}
      & \multirow{2}{*}{Teacher}
      & Teacher & 7.29 & 9.58 & $-2.29$ \\
      & & Student & \textbf{7.51} & \textbf{7.40} & \textbf{+0.11} \\
    \cline{2-6}
      & \multirow{2}{*}{Student}
      & Teacher & 6.64 & 8.38 & $-1.74$ \\
      & & Student & \textbf{7.73} & \textbf{6.42} & \textbf{+1.31} \\
    \hline
    \multirow{4}{*}{FinRAG}
      & \multirow{2}{*}{Teacher}
      & Teacher & 1.40 & 1.40 & $0.00$ \\
      & & Student & \textbf{1.75} & \textbf{1.10} & \textbf{+0.65} \\
    \cline{2-6}
      & \multirow{2}{*}{Student}
      & Teacher & 1.25 & 1.20 & $+0.05$ \\
      & & Student & \textbf{1.30} & \textbf{0.50} & \textbf{+0.80} \\
    \hline
  \end{tabular*}
  \caption{Acquisition and forgetting rates (\%) and learning state values under the two update directions.}
  \label{tab:direction-intervention}
\end{table*}

As shown in Table~\ref{tab:continuation}, ReAscent surpasses the initial teacher on both tasks, whereas direct continuation leads to a decline in accuracy over the matched training windows.
The teacher's learning state value turns negative as forgetting outweighs acquisition, while the student recovers a positive learning state through OPD.
These results suggest that resetting the optimization starting point through OPD restores the model's capacity for further improvement, enabling it to achieve higher performance.

\subsection{Replacing On-Policy Distillation with Supervised Fine-Tuning across Rounds}
\label{sec:replace-opd}

Supervised fine-tuning (SFT) is widely used to distill a teacher's generation policy into a student. However, imitating a fixed set of demonstrations may restrict the student's exploration during subsequent reinforcement learning. We hypothesize that the softer constraints imposed by OPD allow the student to explore a wider range of solutions, thereby raising the performance ceiling of subsequent GRPO training.

To test this hypothesis, we replace OPD in ReAscent with SFT on complete and correct solutions generated by the teacher, keeping the rest of the training procedure unchanged. Both variants start from the same initial teacher $T_0$ and evolve independently over three rounds.

As shown in Table~\ref{tab:strategy-transfer}, OPD outperforms SFT in all three rounds on FinRAG.
Both methods improve over the first two rounds.
In the third round, performance with SFT falls back to nearly its first-round level, whereas OPD retains the earlier gains.
On MedXpertQA, the OPD student surpasses the previous generation's peak accuracy in each of three consecutive rounds. It also consistently outperforms its SFT counterpart across all three rounds.

\subsection{Interventions on the Direction of Parameter Updates}
\label{sec:direction-intervention}

As discussed earlier, we hypothesize that the OPD-based reset preserves the teacher's problem-solving ability while restoring a positive learning state by placing the student in a region of parameter space more favorable for further training.
We observe that despite their similar performance, the OPD student and its teacher follow different parameter update directions during subsequent GRPO training.
This difference may partly explain the recovery of the student's learning state.

To test this hypothesis, we train both models for the same number of GRPO steps and exchange the directions of their net parameter updates while keeping each model's initial weights and update magnitude fixed.
As shown in Table~\ref{tab:direction-intervention}, the student's update direction consistently yields higher acquisition rates and lower forgetting rates across both datasets, regardless of the starting weights.
In particular, applying the student's update direction to the teacher turns its learning state value from nonpositive to positive on both datasets.
These results support our hypothesis that the OPD-based reset provides a more favorable starting point for further reinforcement learning.

\subsection{Choice of Distillation Loss}
\label{sec:opd-loss}

We compare four OPD losses on MedXpertQA to test whether ReAscent's gains depend on the choice of divergence.
All four runs start from the same teacher $T_0$.
We evaluate forward KL, reverse KL, and equally weighted Jensen--Shannon (JS) divergence over the full vocabulary, along with a sampled estimate of reverse KL.

\begin{figure}[h]
  \centering
  \includegraphics[width=\columnwidth]{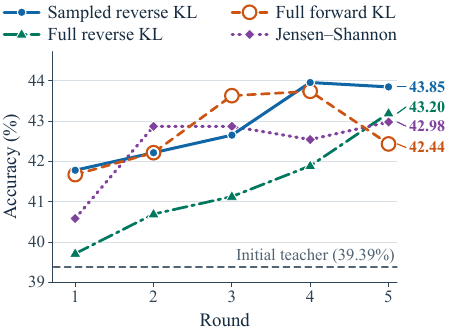}
  \caption{Comparison of four OPD losses on MedXpertQA across five rounds of ReAscent. Each point represents the highest accuracy achieved during the GRPO stage of each round. The horizontal dashed line indicates the accuracy of the initial teacher.}
  \label{fig:opd-loss}
\end{figure}

As shown in Figure~\ref{fig:opd-loss}, all four variants surpass $T_0$ in the first round and achieve further gains in subsequent rounds, indicating that ReAscent supports iterative improvement across different OPD losses.
Full-vocabulary forward KL and sampled reverse KL yield steady gains and reach similar peak accuracies by the fourth round.
JS initially trails both variants but improves more sharply and soon reaches comparable performance.
Full-vocabulary reverse KL exhibits the most consistent upward trend, improving in every round. Although it trails the other three variants for the first four rounds, it overtakes both JS and full-vocabulary forward KL in the fifth.

Overall, ReAscent is relatively insensitive to the choice of OPD loss, achieving comparable peak accuracies across all four variants, with sampled reverse KL holding a slight advantage.
Sampled reverse KL also reduces computational overhead by avoiding an explicit sum over the full vocabulary at each position.
Considering both accuracy and computational efficiency, we adopt sampled reverse KL in our main experiments.

\section{Conclusion}
\label{sec:conclusion}

We identified the deterioration of the model's learning state as a key bottleneck in weight-based recursive self-improvement, as forgetting progressively offsets the gains from acquisition.
To address this bottleneck, we introduced \textbf{ReAscent}, which alternates on-policy distillation (OPD) with reinforcement learning (RL).
By transferring each generation's problem-solving strategies to a student initialized from the original pretrained base model, ReAscent preserves existing capabilities while restoring a positive learning state for subsequent RL.
Our ablation studies further demonstrate the effectiveness of the OPD-based reset in restoring the model's learning state and the robustness of ReAscent in achieving multi-round improvements across different distillation losses.
Across six datasets, ReAscent achieves sustained performance gains over multiple generations without increasing model size or introducing additional training data.
\section{Limitations}
\label{sec:limitations}

Although ReAscent requires no additional training data, each round of on-policy distillation incurs additional computational costs, as the student must sample new reasoning trajectories and the teacher must provide token-level supervision.
Determining when to initiate a new round of distillation under a fixed computational budget remains challenging.
The learning state value reflects the balance between acquisition and forgetting over the preceding training window, and a value near zero may indicate either a short-term fluctuation or a sustained performance plateau.
Estimating the expected gains from continuing reinforcement learning versus initiating a new round of distillation is therefore essential for determining the timing of iterations and allocating computational resources efficiently.

Selecting an appropriate teacher for each round presents another challenge in recursive self-improvement.
The model with the strongest problem-solving ability may not be the most effective teacher for the next generation.
As discussed in Section~\ref{sec:method}, the next generation's performance depends on both the problem-solving ability inherited through distillation and the subsequent gains from reinforcement learning.
Students trained by different teachers may achieve similar performance after distillation yet exhibit different acquisition and forgetting rates during reinforcement learning.
Directly comparing these rates requires training a separate student for each candidate teacher.
How to efficiently predict the relative performance of these students after both stages of training remains an open problem.

The extent to which recursive self-improvement can sustain performance gains across generations also remains unclear.
Although ReAscent can overcome the performance plateau reached in a single run of reinforcement learning, the gains from subsequent reinforcement learning may eventually become just sufficient to offset the performance loss incurred during distillation, even when acquisition exceeds forgetting.
With model size, training problems, and verification rules held fixed, we cannot yet predict how many rounds of improvement ReAscent can sustain.
Further research is needed to identify the factors that ultimately limit recursive self-improvement and to mitigate diminishing returns across generations.

Finally, our understanding of how on-policy distillation restores the model's learning state remains incomplete.
As shown in Section~\ref{sec:direction-intervention}, when the initial weights and update magnitude are held fixed, the student's update direction consistently yields a higher acquisition rate and a lower forgetting rate than the teacher's, regardless of the starting weights.
While these results provide empirical evidence for the recovery of the learning state, they do not explain why distillation induces such favorable update directions.
A theoretical account of how on-policy distillation reshapes the model's parameter space and subsequently affects gradient interference across problems during reinforcement learning remains to be developed.

\bibliography{custom}
\clearpage

\appendix

\section{Experimental Details}
\label{app:experimental-details}

\subsection{Implementation of ReAscent}
\label{app:implementation}

ReAscent can be readily implemented by following Algorithm~\ref{alg:reascent}.
Our implementation uses slime \citep{slime_github} with Megatron for training and SGLang for rollouts.
Since we use the standard procedures for on-policy distillation (OPD) and group relative policy optimization (GRPO) without modification, researchers can reproduce ReAscent in any framework that supports both methods.
We therefore do not provide a separate GitHub repository.

At the start of round $r$, we initialize a new student from the original pretrained base model $M_0$ and freeze the previous generation $T_{r-1}$ as its teacher.
We use sampled reverse KL for OPD.
For each token sampled by the student, both models compute its log probability given the same prefix.
We subtract the student's log probability from the teacher's and hold the resulting token-level advantage fixed during the update.

After distillation, we retain the student's weights and reset the optimizer.
The student then trains independently with GRPO using only verifier rewards.
The GRPO checkpoint with the highest evaluation accuracy in round $r$ becomes the teacher $T_r$ for the next round.
Appendices~\mbox{\ref{app:data}--\ref{app:teacher-selection}} describe the data preparation, training configuration, answer verification procedures, and checkpoint selection criteria.

\begin{algorithm}[H]
\caption{ReAscent training procedure}
\label{alg:reascent}
\small
\algrenewcommand{\algorithmicrequire}{\textbf{Input}\enspace}
\begin{algorithmic}[1]
\Require Base model $M_0$, dataset $\mathcal D$, verifier $V$, rounds $R$
\State $T_0 \gets \Call{TrainGRPO}{M_0,\mathcal D,V}$
\For{$r=1,\ldots,R$}
  \State Freeze $T_{r-1}$ and initialize the student $\pi_\theta$ from $M_0$
  \For{each \textbf{OPD} batch $B$ from $\mathcal D$}
    \State $Y \gets \Call{Rollout}{\pi_\theta,B}$
    \State $q_{y,t} \gets \pi_{T_{r-1}}(\cdot\mid x,y_{<t})$ for each prefix in $Y$
    \State $\pi_\theta \gets \Call{OPDStep}{\pi_\theta,B,Y,q}$
  \EndFor
  \For{each \textbf{GRPO} batch $B$ from $\mathcal D$}
    \State $Y_x \gets \Call{GroupRollout}{\pi_\theta,x}$ for each $x\in B$
    \State $A_x \gets \Call{Normalize}{\{V(x,y_i)\}_{y_i\in Y_x}}$
    \State $\pi_\theta \gets \Call{GRPOStep}{\pi_\theta,\{(x,Y_x,A_x)\}_{x\in B}}$
  \EndFor
  \State $T_r \gets$ the best GRPO checkpoint from this round
\EndFor
\State \Return $T_0,\ldots,T_R$
\end{algorithmic}
\end{algorithm}

\subsection{Dataset Construction}
\label{app:data}

We train a separate model for each of the six tasks.
Table~\ref{tab:app-splits} summarizes the data splits.
Across generations, we keep the training questions and verification rules fixed.
Each student generates its own responses during both OPD and GRPO.

\begin{table}[htbp]
  \centering
  \small
  \setlength{\tabcolsep}{2pt}
  \renewcommand{\arraystretch}{1.12}
  \begin{tabular*}{\columnwidth}{@{\extracolsep{\fill}}lrrl@{}}
    \hline
    Dataset & Train & Eval. & Evaluation split \\
    \hline
    MathQA        & 4,096 & 2,985 & Official test \\
    GSM8K         & 4,096 & 1,319 & Official test \\
    TACO          & 4,096 & 1,149 & Custom \\
    MedXpertQA    & 1,536 &   919 & Custom \\
    CommonsenseQA & 4,096 & 1,221 & Official validation \\
    FinRAG        & 4,096 & 2,000 & Custom \\
    \hline
  \end{tabular*}
  \caption{Training and evaluation set sizes and the source of the evaluation split for each task.}
  \label{tab:app-splits}
\end{table}

For MathQA, GSM8K, CommonsenseQA, and FinRAG, we first sort the eligible training examples by identifier.
Using random seed~17, we sample 4,096 questions uniformly without replacement for each training set.
We then use seed~18 to draw a separate development set of 512 questions per task from the remaining examples.

We describe the source, training and evaluation splits, and answer verification rules for each dataset below.

\paragraph{MathQA.}
We sample from the 29,837 training questions in MathQA~\citep{ch4mathqa}, retain all five answer choices, and evaluate on the full official test set.
Some test questions share a template with training questions but differ in their numerical values.
The verifier accepts a response if the predicted option letter (A--E) matches the reference label.

\paragraph{GSM8K.}
We sample from the 7,473 training questions in GSM8K~\citep{ch4gsm8k} and evaluate on the full official test set.
We extract the number after the last delimiter in each reference solution as the target answer.
The verifier removes thousands separators and trailing zeros in the fractional part before checking for an exact numerical match.

\paragraph{CommonsenseQA.}
We sample from the 9,741 training questions in CommonsenseQA~\citep{ch4commonsenseqa} and preserve the original order of the five answer choices.
Because the official test labels are unavailable, we evaluate on the full labeled validation set.
The model must select one option.
The verifier checks whether the predicted letter (A--E) matches the official label.

\paragraph{MedXpertQA.}
MedXpertQA~\citep{ch4medxpertqa} provides no official training split.
We therefore pool the five development questions and 2,450 test questions in its text-only subset.
We shuffle all 2,455 questions using seed~17 and allocate 1,536 to training and 919 to evaluation.
We retain all ten answer choices per question.
After normalizing case and whitespace, we find no overlap in question stems between the two splits.
A response is correct only if it gives a single uppercase letter (A--J) matching the reference label.

\paragraph{TACO.}
We apply a second round of filtering to the 12,898 training problems in TACO-verified, a curated release of TACO~\citep{likaixin2024taco-verified}.
To enable automatic grading, we retain only self-contained problems that use standard input and output.
We exclude problems that require images, starter code, interaction, numerical tolerances, or a special judge to handle multiple valid outputs.

We discard test cases whose input or output exceeds 64~KiB and merge cases with identical inputs.
If the same input has conflicting reference outputs, we discard the entire problem.
Each problem must retain at least three valid test cases with distinct inputs.
The judge ignores case only for yes/no outputs and only when the problem explicitly permits it.
After deduplicating the normalized problem statements, we sort the remaining 5,245 problems by identifier and shuffle them using seed~17.
We use the first 4,096 problems for training and the remaining 1,149 for evaluation.

To limit execution costs while covering a range of input sizes, we sort the test cases for each problem in ascending order of the combined character count of the input and output.
We then select cases at evenly spaced positions in the sorted list.
We use up to 12 cases per problem during training and 24 during evaluation, retaining all valid cases when their number is within the corresponding limit.

We run each generated Python program in an isolated environment with a memory limit of 1~GiB and time limits of three seconds per case and 15 seconds per program.
The judge splits both the program output and the reference output on whitespace and compares the resulting token sequences.
A program is correct only if it passes every selected test case.

\paragraph{FinRAG.}
We use the five-choice version of FinRAG, which combines 7,750 examples from FinQA~\citep{ch4finrag-1} and 4,750 from TAT-QA~\citep{ch4finrag-2}.
Each prompt includes the financial table, accompanying text, question, and answer choices.
The model answers from the supplied context without external retrieval.

We use seed~42 to reserve 2,000 examples for evaluation and sample training questions from the remaining examples.
The verifier requires an exact match between the predicted option letter (A--E) and the reference label.

\subsection{Training Configuration}
\label{app:training-config}

We conduct our experiments on eight servers, each equipped with 128 CPU cores, 1,536~GB of RAM, and eight NVIDIA H200 141GB GPUs.
We train with BF16 mixed precision and enable the model's thinking mode.
We use Adam with a constant learning rate of $10^{-6}$ and a weight decay coefficient of $0.1$.
We set the decay rates for the first and second moments to $0.9$ and $0.98$, respectively.
We disable dropout in both the attention and hidden layers.

\begin{table}[htbp]
  \centering
  \small
  \setlength{\tabcolsep}{2pt}
  \renewcommand{\arraystretch}{1.12}
  \begin{tabular*}{\columnwidth}{@{\extracolsep{\fill}}lcc@{}}
    \hline
    Setting & OPD & GRPO \\
    \hline
    Prompts per update      & 32    & 32 \\
    Responses per prompt    & 4     & 8 \\
    Responses per update    & 128   & 256 \\
    Sampling temperature    & 1.0   & 1.0 \\
    Maximum response length & 8,192 & 8,192 \\
    \hline
  \end{tabular*}
  \caption{Sampling settings for each training stage. Counts per update are totals across all eight GPUs. Response lengths are in tokens.}
  \label{tab:app-sampling}
\end{table}

\paragraph{Initialization and optimization.}
We train the pretrained base model with GRPO to obtain the initial teacher $T_0$.
At the start of round $r$, we freeze the previous generation's teacher $T_{r-1}$ and initialize a new student from the same pretrained base model.
The student minimizes the sampled reverse KL loss on its own trajectories without task rewards.
It then begins independent GRPO training from the distilled weights with a fresh optimizer and no teacher supervision.
We use $[0.80,1.28]$ as the clipping interval for the importance sampling ratio in GRPO.
We set both the reference policy KL penalty coefficient and the entropy bonus coefficient to zero.

\paragraph{Training budget.}
Training may span multiple passes over the same dataset.
We shuffle the training questions at the start of each epoch.
Table~\ref{tab:app-sampling} summarizes the sampling settings for both stages.

For OPD, we train the student for a predetermined number of steps in each round and track the distillation loss to assess convergence.
During GRPO, we monitor training rewards and periodically save and evaluate model checkpoints.
We allow up to 512 GRPO steps per round and apply the stopping criteria in Appendix~\ref{app:teacher-selection}.

\subsection{Answer Verification and Evaluation}
\label{app:verification}

The GRPO reward accounts for both response format and answer correctness.
A response in the required format earns one point and receives one additional point if the answer is correct.
A response with an invalid format receives zero points.

After the reasoning trace, the model must enclose its final answer in exactly one pair of \mbox{\textless answer\textgreater} and \mbox{\textless/answer\textgreater} tags.
Multiple-choice tasks require a single uppercase option letter, GSM8K requires a number without units, and TACO requires syntactically valid Python code.
Appendix~\ref{app:data} describes the verification rules for each task.

We measure accuracy as the proportion of all evaluation questions answered correctly, with no partial credit for valid formatting.
We generate one response per question using greedy decoding with a limit of 8,192 tokens.
We count truncated, aborted, and incorrectly formatted responses as incorrect and retain them in the denominator.

\subsection{Stopping Criteria and Teacher Selection}
\label{app:teacher-selection}

Because the GRPO reward reflects both response format and answer correctness, accuracy can continue to change even after the mean reward stabilizes.
We track mean reward and training accuracy over consecutive training windows and periodically evaluate checkpoints on the same set of questions.

\paragraph{Plateau criterion.}
Under our standard protocol, we save and evaluate a checkpoint every 32 GRPO steps.
We treat a stable mean reward as an initial indication that training is approaching a plateau.
We then examine changes in checkpoint accuracy to determine whether further training still improves performance.
Each new peak in evaluation accuracy within a round resets the 96-step observation window.
We continue training through temporary declines and end the round when three consecutive evaluations fail to exceed the previous peak.
All rounds using this stopping rule ended before step~512.

\paragraph{Teacher selection.}
For each task, we use the evaluation split in Table~\ref{tab:app-splits} both to select teachers and to report performance.
At the end of round $r$, we select the saved GRPO checkpoint with the highest accuracy in that round as the next teacher $T_r$.
If several checkpoints tie for the highest accuracy, we select the earliest one.
The checkpoint immediately after distillation serves only as the starting point for GRPO and is ineligible for teacher selection.

In our method, $K_r$ denotes the number of GRPO updates from the end of distillation to the selected checkpoint.
The computational budget also includes the additional updates used to confirm the plateau.
In every completed round of student training, the selected checkpoint preceded step~512.
We run up to nine rounds per task.

\end{document}